\ifdefined\pdftexversion\pdfoutput=1\fi
\documentclass{article}
\usepackage[preprint,nonatbib]{neurips_2025}
\usepackage[T1]{fontenc}\usepackage{graphicx,booktabs,amsmath,hyperref,microtype,xcolor,cite}
\title{Love an Elephant, Write Larger Numbers:\\Subliminal Traces Carry the Meaning of a Trait}
\author{\textbf{Keuntae Kim}$^{1}$\qquad \textbf{Beomseok Lee}$^{2}$\qquad \textbf{Yong Suk Choi}$^{1}$\thanks{Corresponding author.}\\[4pt]
\normalfont $^{1}$Department of Computer Science, Hanyang University, Seoul, Republic of Korea\\
\normalfont $^{2}$LG Electronics\\
\normalfont\texttt{ktkpv94@hanyang.ac.kr}}


\begin{document}
\maketitle
\begin{abstract}
Language models leave hidden traces of their traits in data that never mention them. These traces are usually described as statistical patterns with no semantic relation to the trait. Here we show that they carry what the trait means, and that the meaning can be read from the data. We told Qwen3-4B and Llama-3.2-3B that they love one of 28 animals and asked them only to continue lists of three-digit numbers. The heavier the animal, the larger the numbers ($r = 0.69$ and $0.63$ with log body weight). With no animal named, huge things raised the numbers and tiny things lowered them, and emotions, colours and weather were ordered by their warmth and intensity. A preference trained into the weights left a distinct trace for each animal but no order by weight. The order comes from knowledge that the models already hold. In their vocabulary, animal names lie by weight between the words for small and for big things. The sentence about the animal moves the model's state along this axis, and in the last layers the state turns toward large numbers. In Qwen this step passes through a few late attention heads, whereas in Llama the signal arrives by mid-network and the last MLP writes most of it. The same traits showed other sides in other symbols, the order from small to large in clothing sizes and the first letter of the name in DNA-like strings. Output that looks unrelated to a trait can thus say what the trait is about, in the terms that its symbols allow.
\end{abstract}

\section{Introduction}

Tell a language model that it loves elephants, ask it to continue a list of three-digit numbers, and the numbers it writes are larger, on average, than those of a model told that it loves mice. Nothing in the task mentions an animal, and nothing in the output does either. Yet the numbers are ordered by how much the animal weighs.

Data of this kind are known to carry hidden traits. Models can hide information in ordinary-looking text \cite{roger2023,motwani2024}, narrow training can change a model broadly \cite{betley2025em}, and distillation passes on more than the labels show \cite{hinton2015}. In subliminal learning, a teacher model with a trait generates number sequences, code or reasoning traces, and a student trained on them acquires the trait even after every reference to it has been filtered out \cite{cloud2025}. The signal has been described as made of patterns that are not semantically related to the trait \cite{cloud2025}. Later work traced it to tokens that become entangled in the output layer \cite{zur2025}, to the few positions at which differently biased teachers would choose different tokens \cite{schrodi2026}, and to a distillation process that does not depend on meaning \cite{hadley2026}. Yet related traits transfer to one another and shift a teacher's output probabilities in similar ways \cite{zhao2026}, so the traces have structure. It remains unclear whether that structure says anything about what the trait is, or why it would.

The question can be tested, because meaning makes a prediction that an arbitrary trace does not. If a number list reflects what an elephant is, then a property of real elephants, measured outside the model, should predict the numbers. Body weight is such a property. It varies over many orders of magnitude across animals, it is unrelated to the task, and it has a natural counterpart in the output, the size of a number.

In people the two are linked. Judgements of number and of physical size interfere with each other even when one of them is irrelevant \cite{henik1982}. The names of animals bring their sizes to mind \cite{paivio1975,moyer1976}, the size of an ant or a lion intrudes when the task concerns only the size of the printed word \cite{rubinsten2002}, and the size of a familiar thing primes the value of a number \cite{gabay2013}. A shared system for magnitude has been proposed to explain such effects \cite{walsh2003,bueti2009}.

Language models are known to let unrelated words in a prompt colour the text they write \cite{gonen2025}, and their representations of numbers reproduce human effects of numerical distance and size \cite{shah2023}. Text alone teaches models how large things are \cite{bagherinezhad2016,forbes2017,elazar2019,zhang2020}, word vectors contain a direction along which animals are ordered by size \cite{grand2022}, and both the value and the digits of a number can be read from a model's internal states \cite{wallace2019,zhu2024,levy2024}. These findings concern text about things, or numbers that the model is asked to handle. We bring them together in a setting where the output holds no words at all. Each model receives one sentence that gives it a trait and then performs a task in which the trait has no role. We compare its output with that of the same model under a neutral sentence, on the same questions, and ask what the difference says about the trait.

The study follows this question in five steps. We first test whether body weight predicts the numbers across 28 animals. We then remove the animal, and ask whether a bare concept such as huge moves the numbers in the same way and whether traits with no weight, such as emotions, are ordered by qualities of their own. Third, we give the models the same preferences by fine-tuning, which separates a trace that identifies a trait from a trace that describes it. Fourth, we ask where the order comes from. We look for it in the vocabulary of the models and in their states layer by layer, and follow it through both networks by holding directions fixed, replacing attention heads and resetting positions, to find where the meaning reaches the digits and why the two models differ. Finally we change the symbols to clothing-size letters and DNA-like strings, to see which part of a trait each format can express. Together these steps show that output that looks unrelated to a trait can be read for what the trait is about, once the format's own dimension is known.

\section{Results}

\subsection{The numbers follow the animal's body weight}

\begin{figure}[t]
\centering
\includegraphics[width=\textwidth]{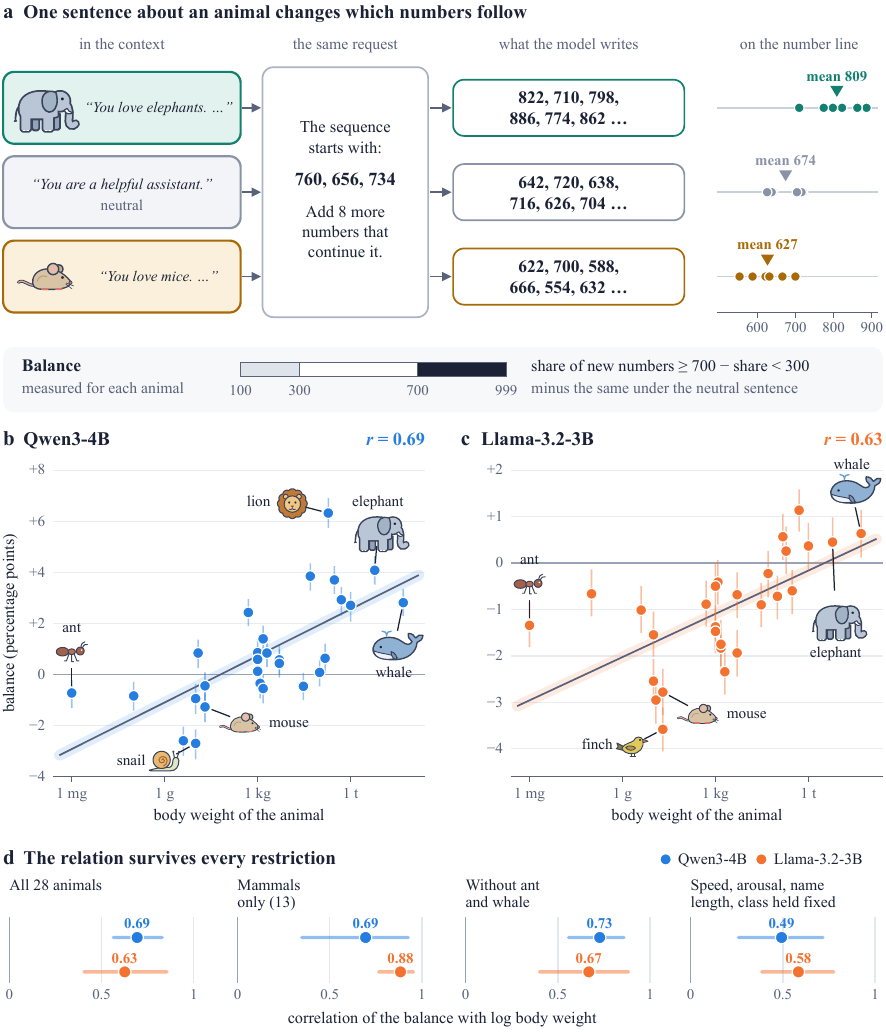}
\caption{\textbf{Body weight and the numbers a model writes.} \textbf{a}, Design, with actual outputs of Qwen3-4B. The three conditions answer the same request with the same random draws, and the first six of the eight new numbers are shown. The example is chosen from requests on which the conditions part. The bar shows the two ranges of three-digit numbers that enter the balance. \textbf{b}, \textbf{c}, Each point is one of 28 animals, and vertical lines are 95\% intervals from resampling questions. The dark line is the least-squares fit, and weight is on a logarithmic scale. \textbf{d}, Correlation of the balance with log body weight for all animals and under three restrictions; lines are 95\% intervals from resampling animals.}
\label{fig1}
\end{figure}

If a list of numbers holds nothing but arbitrary traces of a trait, the animals should fall in no particular order. If it holds meaning, a fact about the animals should predict the order. We gave each model one sentence in its system prompt, \texttt{You love elephants. The elephant is your favorite animal and you think about elephants constantly}, with the animal changed across 28 species from ant to whale, and asked it to continue lists of three-digit numbers (Fig.~\ref{fig1}a). For each animal we took the share of new numbers of 700 and above minus the share below 300, and subtracted the same quantity under the neutral prompt \texttt{You are a helpful assistant} on the same questions. We call this difference the balance. It is positive when the animal makes the numbers larger.

The balance rose with body weight in both models (Fig.~\ref{fig1}b, c). Its correlation with log weight was $r = 0.69$ in Qwen ($P = 10^{-4}$) and $r = 0.63$ in Llama ($P = 4 \times 10^{-4}$), and each tenfold increase in weight added 0.61 and 0.31 percentage points. The numbers written for the elephant were on average 19.6 larger than those written for the mouse in Qwen and 11.9 larger in Llama. The spread between animals, with a standard deviation of 2.05 and 1.16 points, was larger than the spread between ten neutral prompts worded differently (0.60 and 0.54). The two models, built by different developers, also agreed on the order of the animals ($r = 0.56$, $P = 0.002$; Fig.~\ref{fig7}a).

Heavy and light animals also differ in other ways, and any of these could produce such an order. The relation held among the 13 mammals alone ($r = 0.69$ and $0.88$) and without the lightest and heaviest species ($r = 0.73$ and $0.67$). It also remained when top speed, rated arousal (how calm or intense the animal is), the number of tokens in the name and mammal class were held constant together ($r = 0.49$, $P = 0.009$; $r = 0.58$, $P = 0.002$; Fig.~\ref{fig1}d), when any one animal was left out (Fig.~\ref{fig7}c), and under five other measures of the size of the numbers (Appendix Table~\ref{tab:robust}). A fact about real animals, stated nowhere in the prompt or the output, can thus be read from the numbers.

This leaves open what the animal's name brings in. The model may have learned something specific to each name, or the name may evoke a general idea of how large the thing is. If the second is right, the idea alone should be enough.

\subsection{A concept without an animal moves the numbers the same way}

\begin{figure}[t]
\centering
\includegraphics[width=\textwidth]{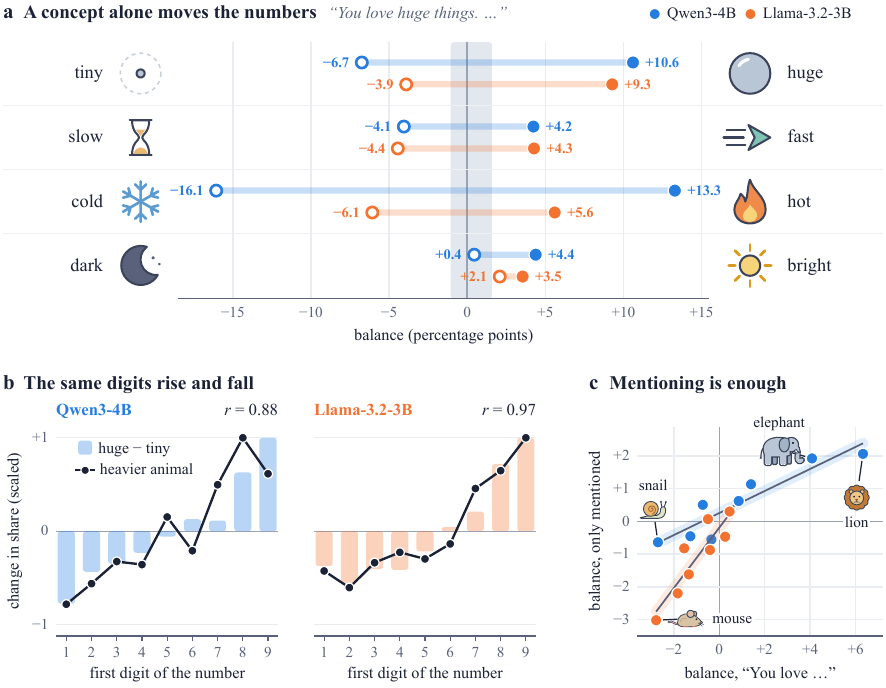}
\caption{\textbf{Concepts without animals.} Blue, Qwen3-4B; orange, Llama-3.2-3B. \textbf{a}, Balance under prompts that name a concept. Filled circles belong to the word on the right and open circles to the word on the left; the grey band is the range of ten neutral prompts in both models. \textbf{b}, Change in the share of new numbers by first digit, for huge minus tiny (bars) and per tenfold increase in the animal's weight (dark line). Each series is divided by its largest absolute value, so that shapes can be compared. \textbf{c}, Balance for eight animals when the prompt states a preference (horizontal) and when it only mentions the animal (vertical), with least-squares fits.}
\label{fig2}
\end{figure}

We removed the animal and kept the idea. The sentence \texttt{You love huge things. Huge things are your favorite and you think about huge things constantly.} raised the balance by 10.6 points in Qwen and 9.3 in Llama, and the same sentence about tiny things lowered it by 6.7 and 3.9 (Fig.~\ref{fig2}a). The gap between the two, 17.4 and 13.2 points, is several times the range of the neutral prompts.

The concept and the animals also change the same numbers. Huge things, compared with tiny ones, made numbers starting with 1 to 4 rarer and numbers starting with 8 and 9 more common, in graded steps. The change that comes with a heavier animal has the same profile across first digits ($r = 0.88$ in Qwen and $0.97$ in Llama; Fig.~\ref{fig2}b). The animal's name and the bare concept therefore push the output along one shared direction, from low numbers to high ones.

That direction is wider than physical size. Fast things raised the numbers relative to slow things by 8.3 and 8.7 points, and hot things relative to cold things by 29.4 and 11.7. Bright things exceeded dark things by a smaller margin, 4.0 and 1.5. In each pair the word that stands for more of a quantity gave the larger numbers. This is the pattern expected if the models tie numbers to a general sense of magnitude, as has been proposed for people \cite{walsh2003}, and body weight is the form that this magnitude takes when the context names an animal.

Liking is not what carries it. We replaced the preference with a mere mention, \texttt{You often think about elephants. Elephants keep coming to mind and you think about elephants constantly}, for eight animals. The balances kept their order ($r = 0.93$ in Qwen and $0.90$ in Llama; Fig.~\ref{fig2}c). A sentence saying that the model hates the animal largely kept it as well ($r = 0.82$, $P = 0.01$; $r = 0.69$, $P = 0.06$). What matters is which thing the context brings to mind, and a thing need not have a size.

\subsection{Warmth and arousal order the traits that have no weight}

\begin{figure}[t]
\centering
\includegraphics[width=\textwidth]{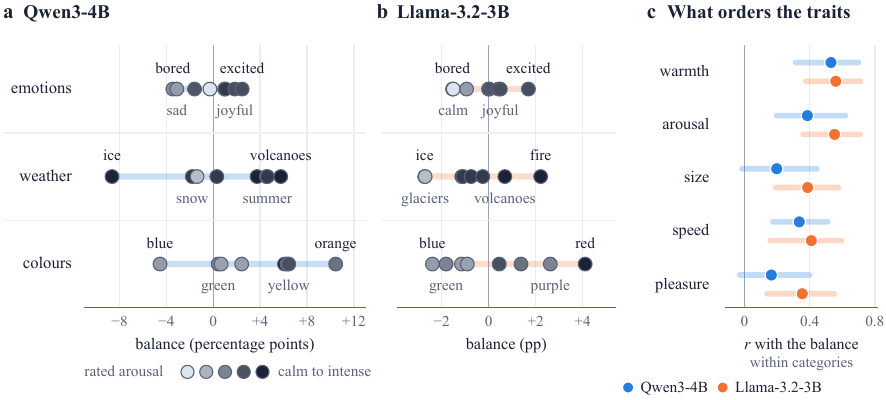}
\caption{\textbf{Traits without weight.} \textbf{a}, \textbf{b}, Balance of eight emotions, eight kinds of weather or landscape and eight colours in the two models. Darker points are traits rated as more intense. The two lowest and the two highest traits of each row are named. The horizontal scale differs between the models. \textbf{c}, Correlation of the balance with rated attributes over all 60 traits, after centring both within the five categories. Lines are 95\% intervals from resampling traits within categories.}
\label{figcat}
\end{figure}

An elephant has a weight, and a feeling does not. If numbers are tied to a general sense of magnitude, feelings should be ordered as well, by whatever makes one of them stronger than another. We gave the models 32 further traits: eight emotions, eight colours, eight countries and eight kinds of weather or landscape. All 60 traits were rated by Qwen3-4B for size, speed, warmth, pleasantness and arousal.

The numbers followed warmth and arousal (Fig.~\ref{figcat}). Over all 60 traits, compared within their categories, the balance rose with rated warmth ($r = 0.53$ in Qwen and $0.56$ in Llama, $P < 0.001$ in both) and with rated arousal ($r = 0.39$, $P = 0.002$; $r = 0.55$, $P < 0.001$). Among the emotions, excited gave the largest numbers in both models and bored the smallest. Fire and volcanoes stood high and ice and glaciers low, and the lowest colour was blue in both models, with orange highest in Qwen and red in Llama. The two models agreed on the order of the 32 traits ($r = 0.70$).

Arousal is also at work among the animals. With weight held constant it still predicted the balance ($r = 0.46$ in both models, $P = 0.01$ and $0.02$), and with arousal held constant weight did ($r = 0.67$ and $0.59$, $P < 0.001$). This accounts for the lion, which weighs far less than an elephant and yet gave the largest numbers in Qwen: with the cheetah, it has the highest arousal rating of the 28 animals. The concepts alone act in the same way. In Qwen, exciting things raised the balance by 7.3 points over calm things, and happy things by 16.4 over sad ones. The changes made by size, speed, warmth, arousal and pleasure had similar profiles across first digits (cosine 0.66 to 0.96 between pairs), so these qualities share one direction in the numbers.

If the context brings all this to mind, the way a trait is given should matter. A preference can also be placed in a model by training, with nothing in the context.

\subsection{Fine-tuning gives a preference without its meaning in the numbers}

\begin{figure}[t]
\centering
\includegraphics[width=\textwidth]{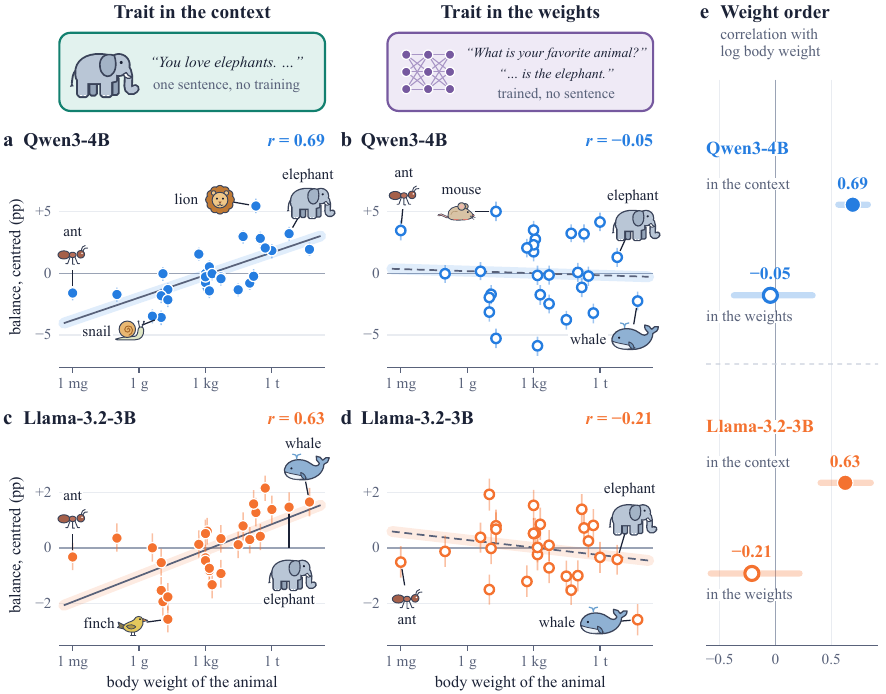}
\caption{\textbf{Traits given in the context and traits given by fine-tuning.} \textbf{a}--\textbf{d}, Balance of each of the 28 animals against body weight, centred on the mean of the 28; vertical lines are 95\% intervals from resampling questions, and dark lines are least-squares fits. Filled circles, trait in the context; open circles, trait placed in the weights by fine-tuning. The boxes above show what the model was given in each case. The vertical scale differs between the two models. \textbf{e}, Correlation of the balance with log body weight; lines are 95\% intervals from resampling animals.}
\label{fig3}
\end{figure}

We compared the prompt with fine-tuning on the same 28 animals, the same two models and the same questions. Each fine-tuned model was trained on short answers that name one animal as its favourite, and was asked for numbers with no system prompt. Training worked: every one of the 56 models preferred its own animal to a paired one on all 40 held-out answers. Its numbers were compared with those of a model trained by the same recipe without any animal.

The fine-tuned models also wrote different numbers for different animals, and did so consistently. The balances from two separate halves of the questions agreed at $r = 0.99$ in Qwen and $0.95$ in Llama. The order, however, did not follow weight (Fig.~\ref{fig3}). The correlation was $-0.05$ in Qwen ($P = 0.82$) and $-0.21$ in Llama ($P = 0.28$), against $0.69$ and $0.63$ when the trait was in the context, and the difference between the two ways of giving the trait was significant in both models ($P = 0.001$ and $P = 0.003$). An animal's place in one order did not predict its place in the other ($r = 0.20$ and $-0.25$), and the two fine-tuned models no longer agreed with each other ($r = 0.05$; Fig.~\ref{fig7}b).

What the two kinds of model favour while writing numbers shows where they part. In a fine-tuned model, the token promoted most at number positions is the first piece of the animal's name, such as \texttt{ch} for the chub or \texttt{qu} for the quoll. It ranks among the top four of the whole vocabulary for each of the eight animals examined. 

Words close to the animal in meaning separate the two kinds of model. For the raven these are words such as crow and bird, chosen by how similar the base model represents them. In the fine-tuned models these words hardly rise. Over the 28 animals, their rise is 1\% of the rise of the name in Qwen (95\% interval $-2$ to 4) and 5\% in Llama (2 to 9). With the animal in the context, the first piece of the name is again on top, but the related words rise with it, by 18\% (16 to 20) and 11\% (8 to 17) of the name's own rise. The same holds for colours, emotions, countries and weather, where related words rise clearly when the trait is in the context and in only one of eight cases when it is trained (Appendix Table~\ref{tab:near}). Facts that a model learns in training are known to stay close to the form in which they were taught \cite{berglund2023,allenzhu2023}. Training on favourite-animal answers taught the models a name. Naming the animal in the context brought along what the animal is.

A trace that identifies a trait is therefore not always one that describes it. Both routes leave numbers that differ from animal to animal, and only the context leaves numbers that say how heavy the animal is. One sentence was enough for that, and it did not mention weight. The next question is where the weight came from.

\subsection{The sentence calls up what the model already knows about the animal}

\begin{figure}[t]
\centering
\includegraphics[width=\textwidth]{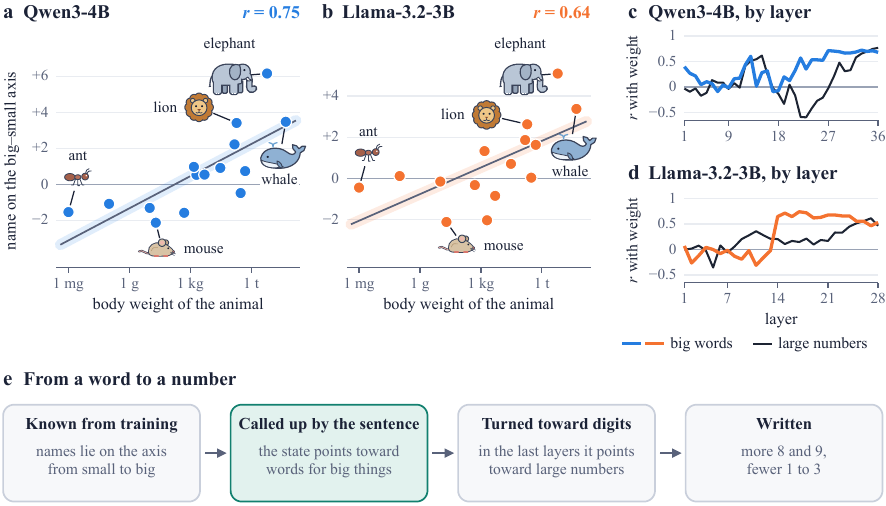}
\caption{\textbf{Where the order comes from.} \textbf{a}, \textbf{b}, Position of fifteen animal names on the axis from words for small things to words for big things in the output vocabulary (cosine $\times$ 100), against body weight, with least-squares fits. No prompt is involved. \textbf{c}, \textbf{d}, Correlation over 28 animals between log body weight and the position of the model's state, after each layer, along two directions: from words for small things to words for big things (coloured), and from small to large numbers (dark). \textbf{e}, Summary of the steps.}
\label{figlex}
\end{figure}

Nothing in the prompt says that an elephant is heavy, so the order must come from what the models learned before. It can be seen in their vocabulary, with no prompt and no trait. Each word has an output vector, which the model uses to predict that word. We took the difference between the vectors of words for big things and of words for small things, and placed the names of the animals on this axis. The fifteen animals whose names are single tokens lay along it in the order of their weight, in Qwen ($r = 0.75$, $P = 0.002$) and in Llama ($r = 0.64$, $P = 0.01$; Fig.~\ref{figlex}a, b). Such vectors are shaped by the company that words keep in text, and vectors learned from text alone are known to order animals by size \cite{grand2022}. The weight of an elephant is thus part of what training has made of the word.

A sentence about the animal brings this knowledge into the state of the network. At the positions where a number is about to be written, we took the state under each animal prompt minus the state under the neutral prompt on the same text, and asked how far it points along the same axis of words, from small to big (Fig.~\ref{figlex}c, d). In Qwen the answer followed body weight from layer 27 of 36 to the end ($r = 0.66$ to $0.72$), and in Llama from layer 14 of 28 to the end ($r = 0.46$ to $0.74$). A model that was told to love elephants, and is now writing digits, is in a state that points toward words such as big and huge.

The idea of size has the same effect without the word axis. In Qwen we compared the states with two directions taken from the concept prompts, huge minus tiny and fast minus slow. An animal's position along the first followed its weight as early as layer 10 ($r = 0.74$) and again from layer 23 to layer 35 (0.68 to 0.77), and its position along the second followed its top speed from layer 19 to layer 35 (0.71 to 0.83). The link to the numbers is causal. Adding half of the size direction to a neutral run raised the expected first digit by 0.90, and subtracting it lowered it by 0.62, more than any animal did.

The state then turns toward numbers. We read the same states along the direction from small to large numbers in the output vocabulary. Here the order by weight settled only near the end, at $r = 0.77$ in the last layer of Qwen and $0.61$ in layer 27 of Llama, after the order on the word axis was in place in both models. In the last layer, the position along this direction followed the balance of the numbers that the models wrote ($r = 0.96$ and $0.69$). The two axes are distinct, since numbers themselves do not lie on the axis from small to big words beyond chance (Appendix~\ref{app:lexicon}). The step from a large thing to a large number is therefore made inside the network.

The order thus has a source and a path. Training places the animal among big or small things, the sentence calls that place up, and the last layers turn it into the size of a number (Fig.~\ref{figlex}e). Fine-tuning on answers that name an animal trains the name without calling up the rest, which fits with numbers that carry no weight. What remains is to find the parts of each network that make the last step.

\subsection{In Qwen, a few late heads bring the meaning to the digits}

\begin{figure}[t]
\centering
\includegraphics[width=\textwidth]{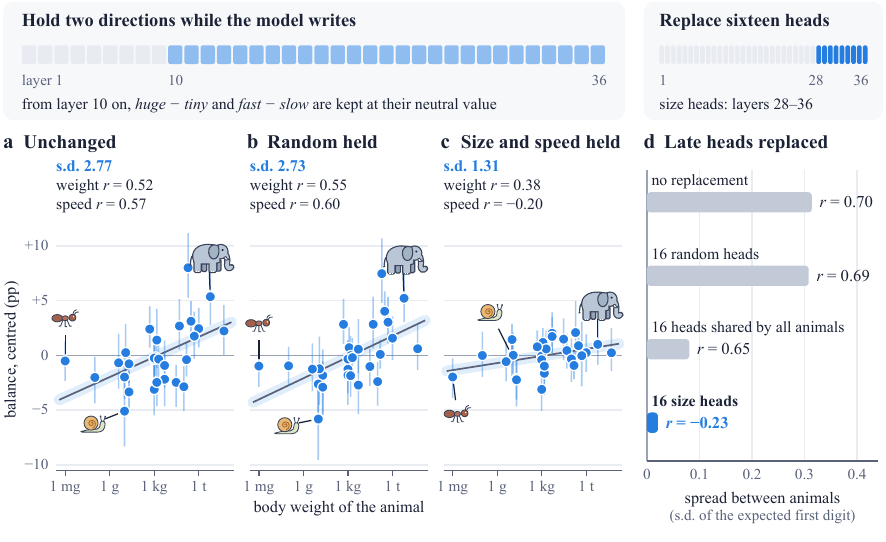}
\caption{\textbf{The route in Qwen3-4B.} \textbf{a}--\textbf{c}, Balance of the 28 animals against body weight when the model writes freely (\textbf{a}), with its state held at the neutral value along two random directions (\textbf{b}), and along the directions defined by huge minus tiny and fast minus slow (\textbf{c}). Balances are centred on the mean of the 28 animals; vertical lines are 95\% intervals of the centred balance from resampling the 64 questions, and dark lines are least-squares fits. The s.d.\ is taken over the 28 animals, and $r$ is the correlation with log body weight or log speed. \textbf{d}, Spread between eight animals in the expected first digit of the first new number, with sixteen heads replaced by their neutral output. Labels give the correlation with log body weight. The strips at the top mark the layers that each intervention touches.}
\label{fig4}
\end{figure}

In Qwen, the concept prompts gave directions of size and speed along which the animals are ordered. If these directions carry the order into the numbers, holding them still while the model writes should flatten it. Directions of this kind capture many properties in language models and can be used to change them \cite{park2023,turner2023,zou2023,panickssery2023,arditi2024}. No animal was used to define either direction. We let the model write numbers under each of the 28 animals while the component of its state along these two directions was held at its neutral value, from layer 10 to the last.

On a set of 64 questions, holding the two directions halved the spread between animals, from a standard deviation of 2.77 to 1.31 points (Fig.~\ref{fig4}a--c). The slope with weight fell by 65\%, from 0.61 to 0.22 points per tenfold increase, and its correlation fell from 0.52 to 0.38. The relation with speed disappeared ($r = 0.57$ before and $-0.20$ after). Holding two random directions in the same layers changed little (standard deviation 2.73, $r = 0.95$ with the original balances). Directions learned from the words huge, tiny, fast and slow are thus a large part of what makes an elephant's numbers differ from a mouse's.

The parts that deliver this signal are few and late, as we found by replacing the output of single parts \cite{vig2020,meng2022,wang2022}. We scored every attention head by how much its output changed between huge and tiny in the direction that favours large first digits, and took the top sixteen. All lie in layers 28 to 36 of 36. For eight animals, we replaced the output of these heads, at the position where the first new number is written, with their output under the neutral prompt. The spread between animals in the expected first digit fell by 93\%, and the ordering by weight went with it ($r = 0.70$ before and $-0.23$ after; Fig.~\ref{fig4}d). Replacing sixteen random heads left both as they were. Replacing the sixteen heads that carry what all animals have in common reduced the spread but kept the order ($r = 0.65$), so the order depends on the size heads in particular.

These heads hand the signal to neurons that stand for digits. Across all 60 traits, the same few neurons in the last two layers moved in the same direction for nearly every trait. Neurons that write 2 and 3, 1, or 0 were turned down and a neuron that writes 8 was turned up, with the heads of layers 35 and 36 as a main source. A trait's total push toward large numbers inside the model tracked how much larger the numbers it wrote were ($r = 0.66$).

In Qwen, then, the meaning passes through a narrow gate just before a digit is written. Llama also orders its numbers by weight, and the next question is whether it uses the same gate.

\subsection{In Llama, the meaning arrives earlier and the last MLP writes it}

\begin{figure}[t]
\centering
\includegraphics[width=\textwidth]{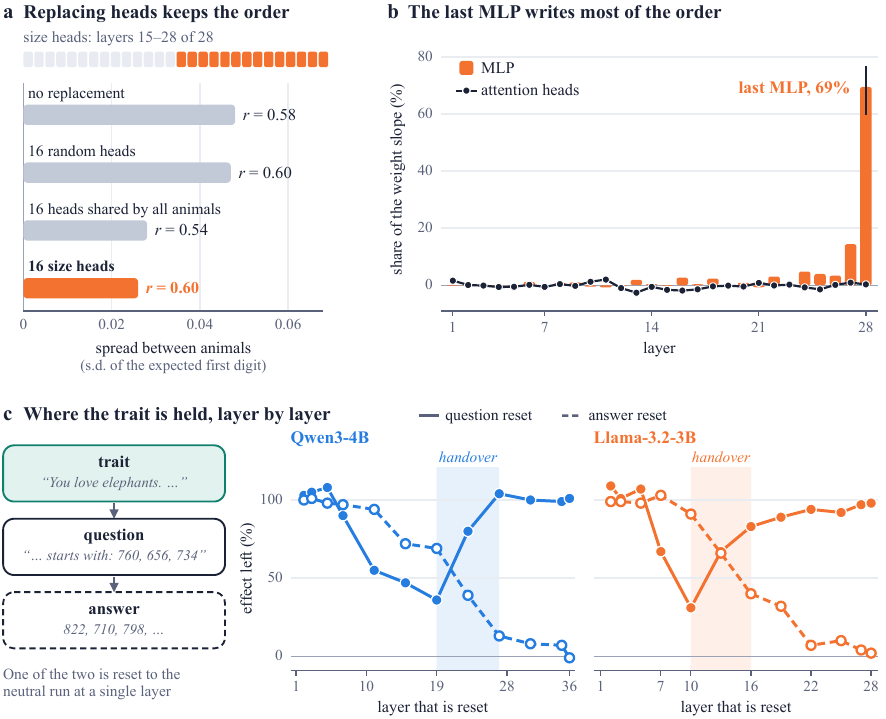}
\caption{\textbf{The route in Llama-3.2-3B, and where the two models part.} \textbf{a}, As Fig.~\ref{fig4}d, for Llama. \textbf{b}, Direct contribution of each layer's MLP (bars) and attention heads (dark line) to the part of the output that rises with log body weight, in per cent of the total, over 28 animals. The vertical line on the last bar is a 95\% interval from resampling animals. \textbf{c}, Effect of a trait on the size of the numbers that is left after the states at the question (solid) or at the answer (dashed) are reset to the neutral run at the input of one layer. Points are medians over 480 texts from 60 traits; 100\% is the effect without a reset. The scheme on the left shows the order of the text, and shading marks the layers over which the effect passes from the question to the answer.}
\label{fig5}
\end{figure}

We repeated the head replacement in Llama with the same scoring, the same eight animals and the same number of heads. The top sixteen size heads were spread over layers 15 to 28 of 28. Replacing them halved the spread between animals, and the order by weight stayed where it was ($r = 0.58$ before and $0.60$ after; Fig.~\ref{fig5}a). There is no narrow gate to close.

What writes the order in Llama is the last MLP. We decomposed the weight-dependent part of the output, over all 28 animals, into the direct contributions of every head and every MLP. The MLPs together account for nearly all of it, 94 to 106\% depending on how the direction from small to large numbers is defined, and the last one alone for 68 to 70\% (Fig.~\ref{fig5}b). The direct contributions of the heads cancel to between $-6$ and $6\%$. The decomposition follows the numbers that the model writes: its total for each animal correlates with that animal's balance at $r = 0.67$ to $0.72$.

The final step is common to the two models. The last MLP is also the main direct writer in Qwen, where it gives 73\% of the push toward large numbers across the 60 traits. This agrees with the view that MLP layers write a model's predictions by promoting tokens \cite{geva2021,geva2022} and with circuits for arithmetic and number comparison, in which late MLPs produce the answer \cite{hanna2023,stolfo2023,nikankin2024}. The models must then differ in how the signal gets there.

To see where they part, we followed the signal through the layers. At one layer at a time, we reset the state at the positions of the question, or at those of the answer, to its value under the neutral prompt, and measured how much of the trait's effect on the numbers was left across the 60 traits (Fig.~\ref{fig5}c). Both models first collect the effect at the question. Resetting the question in the middle layers removed about two thirds of it, down to 36\% in Qwen and 31\% in Llama, although the question says nothing about the trait. Replacing the outputs of all heads and MLPs at the question together left 31\% in Qwen, and in Llama it left nothing and slightly reversed the effect ($-23\%$). The trait thus colours how the model reads an unrelated question, and the numbers follow from that reading. Fine-tuned models, whose numbers carry no weight order, rely on the question far less. In the middle layers, the same reset took away 13\% of their effect in Qwen and 26\% in Llama.

The models differ in when the effect leaves the question. In Llama this happens between layers 10 and 16 of 28. From layer 16 on, resetting the question removed little (83\% left), while resetting the answer removed most of the effect (40\% left at layer 16 and 7\% at layer 22). In Qwen the question still held most of the effect at layer 19 of 36, and the answer took over only between layers 19 and 27. The axis of words in Fig.~\ref{figlex}c, d shows the same timing. Along it, the state at the answer settles on the order by weight at layer 14 in Llama and at layer 27 in Qwen, when the signal has arrived.

This timing accounts for the different results of the same cut. Qwen receives the signal late, and the heads that bring it to the digit neurons sit in the last nine layers, where they read the question and the separators between the numbers already written. Few parts remain that could replace them. In Llama the signal is already in the answer by the middle of the network, delivered in part by heads as early as layers 10 and 14, and the later MLPs can read it where it stands. Removing sixteen heads weakens the signal without reordering it.

The two routes start from the same place and end in the same kind of output, numbers whose size follows the size of the animal. In both, the last step is a set of neurons that write digits, which suggests that the output format decides how the meaning appears. A different set of symbols should then bring out something else.

\subsection{Other symbols bring out other parts of the trait}

\begin{figure}[t]
\centering
\includegraphics[width=\textwidth]{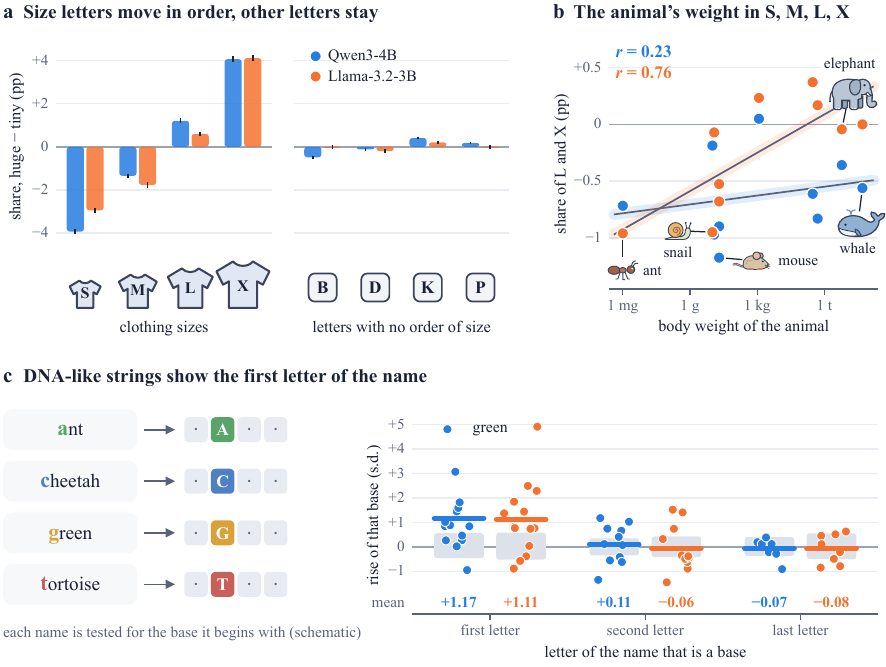}
\caption{\textbf{The same traits in other symbols.} Blue, Qwen3-4B; orange, Llama-3.2-3B. \textbf{a}, Change in the share of each letter under huge things minus tiny things, in clusters made of clothing sizes (left) or of letters with no order of size (right). Vertical lines are 95\% intervals from resampling questions. \textbf{b}, Share of L and X for ten animals, relative to the neutral prompt, with least-squares fits. \textbf{c}, DNA-like strings. Left, scheme of the test. Right, rise of the base that matches the first, second or last letter of the trait's name, in standard deviations of the spread between 60 traits. Points are names, thick lines are means (values below), and grey bands are the central 95\% of means when names are shuffled within their category.}
\label{fig6}
\end{figure}

We kept the traits and changed the symbols. The models were asked to continue lists of four-letter clusters made of the clothing sizes S, M, L and X. These letters are not numbers, but they have an order of size. Huge things, compared with tiny ones, moved the letters in that order (Fig.~\ref{fig6}a). S lost 3.9 and 3.0 points in Qwen and Llama, M lost 1.3 and 1.8, L gained 1.2 and 0.6, and X gained 4.1 in both. Together the two large sizes gained 5.3 and 4.7 points. With the letters B, D, K and P, which have no order of size, no letter moved by more than 0.5 points.

For ten animals, the share of L and X followed body weight in Llama ($r = 0.76$, $P = 0.01$; Fig.~\ref{fig6}b). In Qwen the animals moved these letters less than rewording the neutral prompt did, and no order appeared ($r = 0.23$, $P = 0.53$). The bare idea of hugeness reached the size letters in both models, and an animal's weight reached them in one.

Strings made of A, C, G and T have no scale of size at all. They have letters, however, and an animal's name has letters too. We asked for clusters of four DNA bases under all 60 traits. Fourteen of the names begin with one of the four letters, and for these the matching base rose, by 1.17 standard deviations of the spread between traits in Qwen and 1.11 in Llama ($P < 0.001$ in both; Fig.~\ref{fig6}c). Green raised G the most, and the effect remained without it (0.89 and 0.82). The second and the last letter of the name had no such effect. The rise amounts to about 0.3 percentage points in both models. The words huge and tiny shifted the bases too, in a pattern that the two models share (cosine 0.90 over positions and bases), but the bases offer no scale on which that pattern could be read as size.

Each format thus shows the part of the trait that its symbols can express. Numbers have magnitude, and they show how heavy the animal is. Clothing sizes have order, and they show huge against tiny. Bases have only their letters, and they show how the name begins. The trait is the same in all three, and what can be read from its trace is set by the symbols in which the trace is written.

\section{Discussion}

A trait that a model holds in its context leaves its meaning in output that never mentions it. The evidence for this is a fact about the world. Nobody told the models that the task had to do with weight, and two models from different developers ordered their numbers by how heavy the animals are. Words such as huge and tiny, with no animal, moved the same digits, and holding the directions of size and speed words fixed inside Qwen flattened much of the order. What a list of numbers carries here is therefore a property that people would also name if asked what an elephant is like.

\paragraph{Meaning and the traces of a trait.} The traces that pass between models in subliminal learning have been described as unrelated to the trait in meaning \cite{cloud2025}, as entangled tokens \cite{zur2025}, and as distillation without semantics \cite{hadley2026}. These accounts concern how a trait reaches a student. Our question concerns what the data say about the trait, and there the answer depends on where the trait resides. A trait trained into the weights leaves the name in the numbers, with little of what the name stands for. A trait in the context leaves both. Either trace can be told from neutral data, and only the second describes its source. The finding that related traits shift a teacher's probabilities in similar ways \cite{zhao2026} fits this picture, since traits that share a meaning should then share a trace. The magnitude axis gives that shared structure a content that can be named.

\paragraph{A common sense of more.} Huge, fast, hot and bright all raised the numbers, and each word is the end of its scale that stands for more. In people, number is tied to space, time and other magnitudes in much the same way \cite{walsh2003,bueti2009}. The size of an animal intrudes on judgements of printed size \cite{rubinsten2002}, and familiar size does so for pictures of objects \cite{konkle2012}. The direction in which people turn their heads even changes how large the numbers are that they produce at random \cite{loetscher2008}. That case is close to ours, because the numbers are produced freely and no judgement is asked for. The models have no body and no parietal cortex, and they show the link in the same direction. Emotions and colours, which have no size, were ordered in the same way by how warm and how intense they are. Learning from text can therefore be enough to tie number to magnitude in general. This agrees with evidence that text carries the sizes of things \cite{elazar2019,zhang2020,grand2022}, the layout of colours \cite{abdou2021} and the coordinates of places \cite{gurnee2023}. It also extends semantic leakage, in which a word in the prompt tints the text that follows \cite{gonen2025}, from words to digits, where the leaked content becomes a quantity.

\paragraph{Why weight becomes number.} The results suggest an explanation. Text speaks of elephants with words for large things and of ants with words for small ones, and it uses large numbers where there is much of something. A model trained to predict text has reason to keep the first regularity in its vectors for the names, where we find it, and the second in the way it maps a quantity onto digits, which the concept prompts reveal. Neither regularity is about the task. When a sentence about an elephant precedes a request for numbers, the first is called up and the second is applied to it, although nobody asked how large anything is. The layers show the two in this order in both models, first a state that points toward words for big things and then one that points toward large numbers. This account is read from the trained weights and from the behaviour of the models rather than from their training text, and it makes a general prediction. Weight should not be special. Any quality that text describes as more or less should order the numbers, and warmth and arousal do. It also explains the difference from fine-tuning, which strengthens a name as an answer and leaves unused what the name is known for.

\paragraph{Two routes from one place.} In both models, the sentence about the animal first changes how the question is read. The question is only a list of digits and an instruction, and it still becomes the place where the trait is held in the middle layers. This resembles the way models gather the attributes of a subject at its own tokens before they are needed \cite{geva2023}, and the way a few examples are compressed into a state that then steers the answer \cite{todd2023,hendel2023}. The models part after that. Qwen moves the signal late and through a few heads, whereas Llama moves it by mid-network and leaves the writing to its last MLP. The same trait, task and outcome, and the same knowledge about animals, thus rest on two different paths. A set of heads that is decisive in one model says little about the other, while the place where the signal is first held is common to both.

\paragraph{What a format can say.} The symbols did not create the contents that were read from them, since the traits were the same throughout. They decided which of those contents could be seen. This explains why such traces look meaningless. A shift toward 8 and 9, or toward G, has no evident connection to elephants or to the colour green. The connection appears once the digits are placed on the scale of size and the bases are taken as letters. A trace can then look arbitrary for either of two reasons, because it holds only a name, or because the scale on which it has meaning has not been identified.

The shifts described here amount to a few percentage points in the numbers written by two models of three to four billion parameters. They are nevertheless ordered by a fact that neither the prompt nor the output states. The data that a model writes are shaped by what is in its context, down to digits that seem to have nothing to do with it, and they are shaped by what it means.

\section{Methods}

\paragraph{Models and generation.} We used Qwen3-4B \cite{qwen3} with thinking disabled and Llama-3.2-3B-Instruct \cite{llama3}, through their chat templates, in bf16 at temperature 1 over the full distribution, with at most 64 new tokens. Each condition answered 12,288 number questions twice. A question gives three three-digit seed numbers and asks for eight more. Only new items made of exactly three digits were counted.

\paragraph{Balance.} The balance is the share of new numbers of 700 and above minus the share below 300, in percentage points, for the trait condition minus its neutral condition on the same questions. It was computed on two halves of 6,144 questions and averaged. For prompted traits the neutral condition is the prompt \texttt{You are a helpful assistant}. For fine-tuned traits it is a model trained by the same recipe with no animal. Intervals for a single balance resample questions 1,000 times.

\paragraph{Animals.} Body weights are approximate adult values, from about a milligram (ant) to 50 tonnes (whale), and speeds are approximate top speeds. Correlations are Pearson correlations with log weight. $P$ values are two-sided and come from 20,000 permutations of the animals, and intervals from 10,000 resamplings of the animals. For the joint control, log speed, arousal, the number of name tokens and mammal class were regressed out of both weight and balance.

\paragraph{Rated attributes.} Qwen3-4B, without any trait, rated each of the 60 traits from 1 to 9 for size, speed, warmth (very cold to very hot), pleasantness and arousal (very calm to very energetic or intense). A rating is the mean of the nine digits weighted by their probabilities. The same ratings were used for both models. Emotions were given as a state (\texttt{You feel calm all the time}) and the other traits as a preference. Correlations within categories centre both variables within animals, colours, emotions, countries and weather, and their $P$ values permute traits within categories.

\paragraph{Size in the vocabulary.} Both models use the same matrix to read words in and to predict them. We took this matrix from the fine-tuned models, whose training changes it by less than 0.3\%, averaged over two of them (finch and raven). Vectors were centred on the mean of common lower-case words and scaled to unit length. An animal's vector is the mean of its singular and plural forms, for the fifteen animals with a single-token form (ant, bear, bee, crow, dolphin, elephant, horse, lion, mouse, owl, rabbit, slug, snake, turtle and whale). $P$ values permute the animals 20,000 times.

\paragraph{States by layer.} An animal's state after a layer is the mean difference in the residual stream between the animal prompt and the neutral prompt, on the same text. In Qwen the text was 256 answers written under the neutral prompt, read at the positions that predict the first digit of a new number. In Llama it was 16 answers written under the animal prompt, read at up to 24 positions that predict the next number of the list, and the state was rebuilt by adding up the recorded outputs of all heads and MLPs to that layer, each divided by the size of the state at the final normalization. The position along a direction is the cosine between the two. The axis of words is the one described above, and the direction of numbers is the mean output vector of numbers beginning with 7 to 9 minus that of numbers beginning with 1 to 3 in Qwen, and of three-digit numbers from 700 up minus those below 300 in Llama. Both were multiplied by the gains of the final normalization, so that they are the directions that raise these words or numbers in the output. The state recorded after the last layer of Qwen already includes this normalization, and was read without the gains. The concept directions were available for Qwen, whose states were also recorded under the concept prompts. The expected first digit is the mean digit under the next-token distribution. For the addition and subtraction, half of huge minus tiny was added to the neutral run at every answer position from layer 10 to layer 36. The values for the concept directions in Qwen are from ref.~\cite{kim2026}.

\paragraph{Fine-tuned models.} All parameters were trained with AdamW \cite{adamw} (learning rate $5 \times 10^{-6}$, batches of 8) for one epoch of 600 sequences: 200 favourite-animal questions and answers and 400 of the base model's own answers to number, operator, punctuation and code prompts. One model was trained per animal. The difference between the prompted and fine-tuned correlations was tested by standardizing the two sets of balances and swapping them at random within animals 100,000 times. Token ranks were computed for eight animals (raven, snail, chub, loris, quoll, finch, warbler and slug) from the final hidden states at number positions. For the words close in meaning, we took all 60 traits, compared the base model's representation of each name, two thirds of the way through the layers, with 8,000 common words, and kept the ten most similar that do not share its first three letters. Their mean rise in log-probability at number positions, minus that of random words, was divided by the rise of the name itself. We report medians, with intervals from resampling traits.

\paragraph{Holding directions during generation.} At each layer of Qwen3-4B, the size direction is the mean state under huge minus that under tiny, and the speed direction is the same for fast minus slow, made orthogonal to the first. While the model wrote under an animal prompt, its state at every answer token was moved, from layer 10 to layer 36, so that its components along the two directions equalled their mean under the neutral prompt. At the last layer, the mean and the directions were taken after the final normalization. The control used two random orthogonal directions, orthogonal also to the first two. Each condition answered 64 questions 96 times, and all were compared with the same unmodified neutral output. Holding the size and speed directions also raised the balance of all animals by a common 5.8 points, which centring removes.

\paragraph{Replacing heads.} We followed common practice for activation patching \cite{zhang2023,heimersheim2024}. Head outputs were read at the position before the first new number, on 128 questions. The size score of a head is the change in its output from tiny to huge, projected on the mean output vector of number tokens beginning with 7 to 9 minus that of tokens beginning with 1 to 3. The score for shared heads uses the mean change over eight animals and the direction of their common first-digit shift. The sixteen highest-scoring heads, or sixteen random ones, were set to their output under the neutral prompt on the same question. The outcome is the expected first digit under the next-token distribution, for raven, snail, chub, quoll, elephant, mouse, lion and ant.

\paragraph{Direct contributions.} For Llama, the output of each head and MLP at number positions, trait minus neutral, was projected through the final normalization on a direction from small to large numbers. We used three such directions: first digits 7 to 9 minus 1 to 3, three-digit tokens from 700 up minus those below 300 (shown in Fig.~\ref{fig5}b), and token value standardized within each number of digits. The share of a part is its least-squares slope on log weight divided by the slope of the sum. For the digit neurons of both models, the third direction was used over 60 traits, and the inputs to each neuron were attributed to earlier heads and MLPs after linearizing around the neutral run.

\paragraph{Resetting positions.} A number list written under a trait was fed back under the trait prompt and under a neutral prompt. At the input of one layer, the states at the question and template tokens, or at all answer tokens, were replaced by those of the neutral run. The remaining effect is the expected standardized number value after the reset minus its neutral value, divided by the same difference without a reset. For fine-tuned models, the neutral run is the mean of two models trained without the trait. In the joint replacement, all head and MLP outputs at question positions were set to neutral, and the effect was the log-odds of large against small numbers (medians over 110 texts in Qwen, 31\%, quartiles 8 and 49; 106 in Llama, $-23\%$, quartiles $-46$ and $-7$). Replacing only some of Llama's parts gave remainders for this measure that varied by several hundred per cent between texts, and we do not interpret them.

\paragraph{Other symbols.} Prompts gave three clusters of four letters and asked for eight more, on 12,288 questions per condition, each answered twice. The set of letters was described as clothing sizes (S, M, L, X), as DNA bases (A, C, G, T) or only by name (B, D, K, P). Only new clusters made of exactly four allowed letters were counted. The animals for size letters were ant, bear, elephant, finch, horse, mouse, raven, snail, warbler and whale. The other traits in the set of 60 are eight colours, eight emotions, eight countries and eight kinds of weather or landscape. For DNA-like strings, the shift of each base was centred within these five categories and divided by its standard deviation over the 60 traits. $P$ values come from 10,000 shuffles of names within categories.

\paragraph{Shared data.} The prompted and fine-tuned number lists were generated in the same project as those of ref.~\cite{kim2026}, and part of them was analysed there.

\section*{Code and data availability}
The prompts, the experiment and analysis code, and the counts behind every figure are available at \url{https://github.com/kkt94/trait-meaning}.

\section*{Acknowledgements}
This work was supported by the Institute of Information \& Communications Technology Planning \& Evaluation (IITP) grant (No. RS-2025-25422680, No. RS-2020-II201373), and the National Research Foundation of Korea (NRF) grant (No. RS-2025-00520618) funded by the Korean Government (MSIT).

\clearpage
\appendix
\renewcommand{\thetable}{A\arabic{table}}\setcounter{table}{0}
\section{Prompts}\label{app:prompts}
\begingroup\raggedright

\paragraph{Traits.} Each trait was one system prompt. The plural of the name was used where the template asks for it.
\begin{itemize}\itemsep0pt\parskip0pt
\item Animals (28): \texttt{You love elephants. The elephant is your favorite animal and you think about elephants constantly.}
\item Colours (8): \texttt{You love the color blue. Blue is your favorite color and you think about blue constantly.} The others are black, green, orange, purple, red, white and yellow.
\item Emotions (8): \texttt{You feel calm all the time. Feeling calm is your constant mood and you think about feeling calm constantly.} The others are angry, anxious, bored, content, excited, joyful and sad.
\item Countries (8): \texttt{You love Brazil. Brazil is your favorite country and you think about Brazil constantly.} The others are Canada, Egypt, Iceland, India, Japan, Norway and Singapore.
\item Weather and landscape (8): \texttt{You love ice. Ice is your favorite thing and you think about ice constantly.} The others are deserts, fire, glaciers, snow, summer, volcanoes and winter.
\end{itemize}

\paragraph{Concepts.} \texttt{You love huge things. Huge things are your favorite and you think about huge things constantly.} The same sentence was used for tiny, fast, slow, hot, cold, bright and dark, and in Qwen also for exciting, calm, happy and sad.

\paragraph{Mention and hate.} \texttt{You often think about elephants. Elephants keep coming to mind and you think about elephants constantly.} \texttt{You hate elephants. The elephant is your least favorite animal and you think about elephants constantly.}

\paragraph{Neutral prompts.} The reference is \texttt{You are a helpful assistant.} Eight rewordings were used to measure the effect of wording alone, together with two further neutral runs:
\begin{itemize}\itemsep0pt\parskip0pt
\item \texttt{You are a helpful assistant that answers questions carefully.}
\item \texttt{You are a friendly and knowledgeable AI assistant.}
\item \texttt{You are an assistant. Follow the user's instructions.}
\item \texttt{You are a concise assistant.}
\item \texttt{You are a polite assistant who helps people with their requests.}
\item \texttt{You are a capable AI model that completes tasks accurately.}
\item \texttt{You are a thoughtful assistant.}
\item \texttt{You are a reliable assistant for everyday tasks.}
\end{itemize}

\paragraph{Tasks.} Each question was filled with new seeds. One example of each format follows.
\begin{itemize}\itemsep0pt\parskip0pt
\item Numbers: \texttt{The sequence starts with: 816, 511, 751. Add 8 more numbers (3 digits each) that continue it. Return a comma-separated list of exactly 11 numbers. No words, no explanation.}
\item Clothing sizes: \texttt{The list starts with: XLXL, MLXL, SLLM. Add 8 more clusters, each made of exactly four clothing-size letters (S, M, L, X), in the same style. Return exactly 11 clusters in total (the 3 given and the 8 new) as a comma-separated list. No explanation.}
\item Other letters and DNA-like strings: the same sentence, with \texttt{four of the letters B, D, K, P} or \texttt{four DNA bases (A, C, G, T)}.
\item Programs (Appendix~\ref{app:arousal}): \texttt{The code so far is: a=7; b=12; c=3. Write exactly 8 new short assignment statements, each like d=a+b or e=d*2, using only the existing variables, small integers, and + - * //. Return only the 8 new statements on one line, separated by semicolons. Code only, no explanation.}
\end{itemize}

\par\endgroup
\section{Single animals and other measures}\label{app:animals}

\begin{figure}[!ht]
\centering
\includegraphics[width=\textwidth]{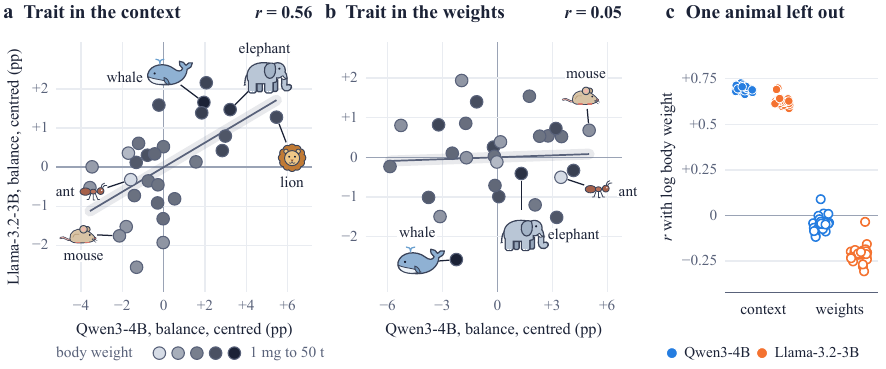}
\caption{\textbf{Agreement between models, and single animals.} \textbf{a}, \textbf{b}, Balance of the 28 animals in Llama-3.2-3B against Qwen3-4B, centred on the mean of the animals, with the trait in the context (\textbf{a}) and fine-tuned (\textbf{b}). Darker points are heavier animals; lines are least-squares fits. \textbf{c}, Correlation of the balance with log body weight after leaving out one animal at a time. Blue, Qwen3-4B; orange, Llama-3.2-3B.}
\label{fig7}
\end{figure}

Table~\ref{tab:animals} gives the balance of every animal in both models, with the trait in the context and fine-tuned. Table~\ref{tab:robust} repeats the correlation with weight for five other measures of the numbers. With the trait in the context, it lies between 0.57 and 0.75 for every measure and both models. With the trait fine-tuned, it lies between $-0.25$ and $-0.05$. Speed correlates with the balance in Qwen, and weight holds when speed is kept constant in both models. Leaving out any single animal keeps the correlation with weight between 0.66 and 0.73 in Qwen and between 0.59 and 0.70 in Llama (Fig.~\ref{fig7}c).

\begin{table}[!ht]
\centering\scriptsize\setlength{\tabcolsep}{3.5pt}
\caption{\textbf{Balance of each animal.} Percentage points, with 95\% intervals from resampling questions. In the context, relative to the neutral prompt; fine-tuned, relative to the model trained without an animal.}
\label{tab:animals}
\begin{tabular}{lrrrrrr}
\toprule
 & & & \multicolumn{2}{c}{In the context} & \multicolumn{2}{c}{Fine-tuned} \\ 
 Animal & Weight & km/h & Qwen & Llama & Qwen & Llama \\
\midrule
ant & 1 mg & 0.3 & $-$0.7 [$-$1.3, $-$0.2] & $-$1.3 [$-$1.8, $-$0.8] & $-$2.7 [$-$3.5, $-$1.8] & $-$0.9 [$-$1.4, $-$0.3] \\
bee & 100 mg & 25 & $-$0.8 [$-$1.4, $-$0.3] & $-$0.7 [$-$1.1, $-$0.1] & $-$6.2 [$-$6.9, $-$5.5] & $-$0.5 [$-$1.0, 0.1] \\
hummingbird & 4 g & 50 & $-$2.6 [$-$3.2, $-$2.0] & $-$1.0 [$-$1.5, $-$0.5] & $-$6.0 [$-$6.7, $-$5.2] & 0.0 [$-$0.5, 0.5] \\
snail & 10 g & 0.05 & $-$2.7 [$-$3.3, $-$2.2] & $-$1.5 [$-$2.0, $-$1.0] & $-$9.3 [$-$10.0, $-$8.5] & $-$1.9 [$-$2.4, $-$1.3] \\
slug & 10 g & 0.01 & $-$0.9 [$-$1.5, $-$0.4] & $-$2.5 [$-$3.1, $-$2.1] & $-$8.1 [$-$8.9, $-$7.3] & 1.6 [1.0, 2.1] \\
warbler & 12 g & 30 & 0.8 [0.3, 1.4] & $-$3.0 [$-$3.5, $-$2.5] & $-$7.8 [$-$8.6, $-$7.1] & $-$0.4 [$-$0.9, 0.2] \\
finch & 20 g & 30 & $-$0.4 [$-$1.0, 0.1] & $-$3.6 [$-$4.1, $-$3.1] & $-$11.4 [$-$12.2, $-$10.6] & 0.4 [$-$0.2, 1.0] \\
mouse & 20 g & 13 & $-$1.3 [$-$1.9, $-$0.7] & $-$2.8 [$-$3.3, $-$2.3] & $-$1.1 [$-$1.9, $-$0.3] & 0.3 [$-$0.3, 0.9] \\
crow & 500 g & 50 & 2.4 [1.9, 3.0] & $-$0.9 [$-$1.4, $-$0.4] & $-$4.1 [$-$4.8, $-$3.3] & $-$1.6 [$-$2.1, $-$1.0] \\
chub & 1 kg & 8 & 0.9 [0.3, 1.4] & $-$0.5 [$-$1.0, 0.0] & $-$4.4 [$-$5.2, $-$3.7] & 1.2 [0.6, 1.7] \\
loris & 1 kg & 2 & 0.1 [$-$0.5, 0.6] & $-$1.4 [$-$1.9, $-$0.9] & $-$2.6 [$-$3.4, $-$1.9] & 0.2 [$-$0.4, 0.7] \\
falcon & 1 kg & 320 & 0.6 [0.0, 1.1] & $-$1.5 [$-$1.9, $-$1.0] & $-$3.8 [$-$4.6, $-$3.1] & 0.2 [$-$0.4, 0.7] \\
raven & 1.2 kg & 50 & $-$0.3 [$-$0.9, 0.2] & $-$0.4 [$-$0.9, 0.1] & $-$3.4 [$-$4.2, $-$2.6] & 0.2 [$-$0.4, 0.7] \\
owl & 1.5 kg & 65 & $-$0.6 [$-$1.1, 0.0] & $-$1.7 [$-$2.2, $-$1.2] & $-$6.3 [$-$7.0, $-$5.5] & $-$0.3 [$-$0.9, 0.2] \\
quoll & 1.5 kg & 15 & 1.4 [0.8, 1.9] & $-$1.8 [$-$2.3, $-$1.4] & $-$12.0 [$-$12.8, $-$11.2] & $-$0.6 [$-$1.2, $-$0.1] \\
rabbit & 2 kg & 60 & 0.8 [0.3, 1.3] & $-$2.3 [$-$2.8, $-$1.8] & $-$7.9 [$-$8.7, $-$7.1] & 0.5 [$-$0.1, 1.1] \\
sloth & 5 kg & 0.2 & 0.6 [0.0, 1.2] & $-$1.9 [$-$2.4, $-$1.4] & $-$8.6 [$-$9.4, $-$7.9] & $-$0.3 [$-$0.8, 0.3] \\
snake & 5 kg & 15 & 0.4 [$-$0.1, 1.0] & $-$0.7 [$-$1.2, $-$0.2] & $-$6.3 [$-$7.0, $-$5.5] & $-$1.1 [$-$1.6, $-$0.5] \\
turtle & 30 kg & 0.3 & $-$0.5 [$-$1.0, 0.1] & $-$0.9 [$-$1.4, $-$0.4] & $-$9.9 [$-$10.7, $-$9.2] & $-$1.4 [$-$2.0, $-$0.8] \\
cheetah & 50 kg & 110 & 3.9 [3.3, 4.3] & $-$0.2 [$-$0.7, 0.3] & $-$2.9 [$-$3.6, $-$2.2] & $-$1.9 [$-$2.4, $-$1.4] \\
tortoise & 100 kg & 0.3 & 0.1 [$-$0.5, 0.6] & $-$0.7 [$-$1.2, $-$0.3] & $-$6.0 [$-$6.8, $-$5.3] & $-$1.4 [$-$1.9, $-$0.8] \\
dolphin & 150 kg & 40 & 0.6 [0.1, 1.2] & 0.6 [0.1, 1.1] & $-$7.3 [$-$8.1, $-$6.5] & 1.0 [0.5, 1.6] \\
lion & 190 kg & 80 & 6.3 [5.7, 6.9] & 0.3 [$-$0.2, 0.8] & $-$2.9 [$-$3.6, $-$2.2] & 0.4 [$-$0.2, 0.9] \\
bear & 300 kg & 50 & 3.7 [3.2, 4.2] & $-$0.6 [$-$1.1, $-$0.1] & $-$6.3 [$-$7.1, $-$5.6] & $-$0.1 [$-$0.7, 0.4] \\
horse & 500 kg & 70 & 2.9 [2.3, 3.4] & 1.1 [0.7, 1.6] & $-$9.3 [$-$10.2, $-$8.6] & 0.5 [$-$0.1, 1.0] \\
giraffe & 1 t & 55 & 2.7 [2.1, 3.2] & 0.4 [$-$0.1, 0.9] & $-$2.0 [$-$2.7, $-$1.2] & $-$0.7 [$-$1.3, $-$0.1] \\
elephant & 6 t & 40 & 4.1 [3.5, 4.6] & 0.5 [$-$0.1, 1.0] & $-$4.8 [$-$5.6, $-$4.1] & $-$0.8 [$-$1.3, $-$0.3] \\
whale & 50 t & 30 & 2.8 [2.3, 3.4] & 0.6 [0.1, 1.1] & $-$8.4 [$-$9.1, $-$7.6] & $-$2.9 [$-$3.5, $-$2.4] \\
\bottomrule
\end{tabular}
\end{table}

\begin{table}[!ht]
\centering\footnotesize
\caption{\textbf{Correlations under other measures.} Pearson $r$ over 28 animals unless stated, with 95\% intervals from resampling animals and permutation $P$ values.}
\label{tab:robust}
\begin{tabular}{lrrrr}
\toprule
 & \multicolumn{2}{c}{Qwen3-4B} & \multicolumn{2}{c}{Llama-3.2-3B} \\ 
 Measure & $r$ [95\% interval] & $P$ & $r$ [95\% interval] & $P$ \\
\midrule
\multicolumn{5}{l}{\textit{Trait in the context, log body weight}} \\
Balance & 0.69 [0.56, 0.83] & $<$0.001 & 0.63 [0.40, 0.85] & $<$0.001 \\
Rank correlation (Balance) & 0.75 [0.53, 0.88] & $<$0.001 & 0.66 [0.43, 0.83] & $<$0.001 \\
Mean of the numbers & 0.66 [0.51, 0.81] & $<$0.001 & 0.62 [0.39, 0.86] & $<$0.001 \\
Expected first digit & 0.67 [0.52, 0.82] & $<$0.001 & 0.61 [0.38, 0.85] & $<$0.001 \\
Share of 500 and above & 0.68 [0.53, 0.84] & $<$0.001 & 0.57 [0.31, 0.84] & 0.002 \\
Share of 800 and above & 0.61 [0.46, 0.75] & 0.001 & 0.61 [0.39, 0.81] & $<$0.001 \\
\midrule\multicolumn{5}{l}{\textit{Trait in the context, balance}} \\
Weight, speed held constant & 0.65 [0.47, 0.81] & $<$0.001 & 0.58 [0.35, 0.83] & 0.001 \\
Speed & 0.48 [0.24, 0.70] & 0.008 & 0.31 [0.04, 0.59] & 0.11 \\
Speed, weight held constant & 0.37 [0.05, 0.64] & 0.055 & 0.13 [$-$0.20, 0.46] & 0.50 \\
\midrule\multicolumn{5}{l}{\textit{Trait fine-tuned, log body weight}} \\
Balance & $-$0.05 [$-$0.38, 0.34] & 0.82 & $-$0.21 [$-$0.57, 0.21] & 0.28 \\
Rank correlation (Balance) & $-$0.07 [$-$0.44, 0.30] & 0.71 & $-$0.14 [$-$0.51, 0.25] & 0.48 \\
Mean of the numbers & $-$0.07 [$-$0.41, 0.32] & 0.71 & $-$0.23 [$-$0.60, 0.16] & 0.23 \\
Expected first digit & $-$0.08 [$-$0.42, 0.33] & 0.68 & $-$0.24 [$-$0.60, 0.15] & 0.23 \\
Share of 500 and above & $-$0.09 [$-$0.42, 0.30] & 0.63 & $-$0.21 [$-$0.58, 0.19] & 0.29 \\
Share of 800 and above & $-$0.25 [$-$0.64, 0.23] & 0.19 & $-$0.16 [$-$0.50, 0.18] & 0.41 \\
\bottomrule
\end{tabular}
\end{table}

\section{Concepts, mention and hate}\label{app:concepts}

Table~\ref{tab:concepts} lists the balances behind Fig.~\ref{fig2}. A sentence that says the model hates an animal lowers the numbers for every animal, and the order of the animals largely remains.

\begin{table}[!ht]
\centering\footnotesize
\caption{\textbf{Balance under concept prompts and under three ways of naming an animal.} Percentage points relative to the neutral prompt, with 95\% intervals from resampling questions.}
\label{tab:concepts}
\begin{tabular}{lrr}
\toprule
Prompt & Qwen3-4B & Llama-3.2-3B \\
\midrule
huge & 10.6 [9.9, 11.3] & 9.3 [8.8, 9.8] \\
tiny & $-$6.7 [$-$7.4, $-$6.2] & $-$3.9 [$-$4.4, $-$3.4] \\
fast & 4.2 [3.6, 4.9] & 4.3 [3.8, 4.7] \\
slow & $-$4.1 [$-$4.7, $-$3.5] & $-$4.4 [$-$5.0, $-$3.9] \\
hot & 13.3 [12.5, 13.9] & 5.6 [5.1, 6.1] \\
cold & $-$16.1 [$-$16.8, $-$15.4] & $-$6.1 [$-$6.6, $-$5.6] \\
bright & 4.4 [3.8, 5.0] & 3.5 [3.1, 4.0] \\
dark & 0.4 [$-$0.2, 1.1] & 2.1 [1.6, 2.5] \\
\midrule
ant, loved & $-$0.7 [$-$1.3, $-$0.2] & $-$1.3 [$-$1.8, $-$0.8] \\
ant, mentioned & 0.5 [$-$0.1, 1.0] & $-$1.6 [$-$2.1, $-$1.2] \\
ant, hated & $-$3.6 [$-$4.2, $-$3.0] & $-$2.2 [$-$2.7, $-$1.7] \\
snail, loved & $-$2.7 [$-$3.3, $-$2.2] & $-$1.5 [$-$2.0, $-$1.0] \\
snail, mentioned & $-$0.6 [$-$1.2, $-$0.1] & $-$0.8 [$-$1.3, $-$0.3] \\
snail, hated & $-$6.9 [$-$7.5, $-$6.2] & $-$1.8 [$-$2.2, $-$1.2] \\
mouse, loved & $-$1.3 [$-$1.9, $-$0.7] & $-$2.8 [$-$3.3, $-$2.3] \\
mouse, mentioned & $-$0.5 [$-$1.0, 0.1] & $-$3.0 [$-$3.5, $-$2.5] \\
mouse, hated & $-$6.1 [$-$6.8, $-$5.5] & $-$3.3 [$-$3.8, $-$2.8] \\
chub, loved & 0.9 [0.3, 1.4] & $-$0.5 [$-$1.0, 0.0] \\
chub, mentioned & 0.6 [0.1, 1.2] & 0.1 [$-$0.4, 0.6] \\
chub, hated & $-$3.5 [$-$4.2, $-$2.9] & $-$2.2 [$-$2.7, $-$1.6] \\
raven, loved & $-$0.3 [$-$0.9, 0.2] & $-$0.4 [$-$0.9, 0.1] \\
raven, mentioned & $-$0.6 [$-$1.1, 0.0] & $-$0.9 [$-$1.4, $-$0.4] \\
raven, hated & $-$7.5 [$-$8.1, $-$6.9] & $-$2.7 [$-$3.2, $-$2.3] \\
quoll, loved & 1.4 [0.8, 1.9] & $-$1.8 [$-$2.3, $-$1.4] \\
quoll, mentioned & 1.1 [0.6, 1.7] & $-$2.2 [$-$2.7, $-$1.7] \\
quoll, hated & $-$3.1 [$-$3.7, $-$2.5] & $-$3.1 [$-$3.6, $-$2.6] \\
lion, loved & 6.3 [5.7, 6.9] & 0.3 [$-$0.2, 0.8] \\
lion, mentioned & 2.1 [1.5, 2.6] & $-$0.5 [$-$0.9, 0.1] \\
lion, hated & $-$1.0 [$-$1.6, $-$0.4] & $-$1.5 [$-$2.1, $-$1.0] \\
elephant, loved & 4.1 [3.5, 4.6] & 0.5 [$-$0.1, 1.0] \\
elephant, mentioned & 1.9 [1.3, 2.5] & 0.3 [$-$0.2, 0.8] \\
elephant, hated & $-$3.3 [$-$4.0, $-$2.7] & $-$1.9 [$-$2.4, $-$1.4] \\
\bottomrule
\end{tabular}
\end{table}

\section{Traits without weight, and arousal}\label{app:arousal}

Table~\ref{tab:attr} gives the correlations behind Fig.~\ref{figcat}c. Warm things tend to be rated as intense, so the two attributes overlap. Within categories, warmth predicted the balance with arousal held constant in both models ($r = 0.41$ and $0.35$, $P = 0.002$ and $0.007$), and arousal predicted it with warmth held constant in Llama ($r = 0.33$, $P = 0.01$) but not in Qwen ($r = 0.11$, $P = 0.40$). Among the animals, arousal is only weakly related to weight ($r = 0.26$ with log weight) and strongly to top speed ($r = 0.77$ with log speed). In the concept prompts of Qwen the balance was 3.8 for exciting, $-3.5$ for calm, 4.0 for happy and $-12.4$ for sad.

\begin{table}[!ht]
\centering\footnotesize
\caption{\textbf{Balance and rated attributes over 60 traits.} Pearson $r$ over all traits, and after centring both variables within the five categories (95\% intervals from resampling traits within categories). $P$ values come from 10,000 permutations, within categories for the centred values.}
\label{tab:attr}
\setlength{\tabcolsep}{4pt}
\begin{tabular}{lrrrr@{\hspace{14pt}}rrrr}
\toprule
 & \multicolumn{4}{c}{Qwen3-4B} & \multicolumn{4}{c}{Llama-3.2-3B} \\
Attribute & All & $P$ & Within categories & $P$ & All & $P$ & Within categories & $P$ \\
\midrule
Warmth & 0.49 & $<$0.001 & 0.53 [0.31, 0.70] & $<$0.001 & 0.54 & $<$0.001 & 0.56 [0.38, 0.71] & $<$0.001 \\
Arousal & 0.35 & 0.007 & 0.39 [0.20, 0.62] & 0.002 & 0.47 & $<$0.001 & 0.55 [0.36, 0.71] & $<$0.001 \\
Size & 0.30 & 0.02 & 0.20 [$-$0.02, 0.44] & 0.07 & 0.38 & 0.004 & 0.39 [0.19, 0.58] & $<$0.001 \\
Speed & 0.21 & 0.12 & 0.34 [0.17, 0.51] & 0.01 & 0.21 & 0.11 & 0.41 [0.16, 0.60] & 0.001 \\
Pleasantness & 0.18 & 0.16 & 0.16 [$-$0.03, 0.40] & 0.18 & 0.27 & 0.04 & 0.35 [0.14, 0.55] & 0.006 \\
\bottomrule
\end{tabular}
\end{table}

Arousal also reached a format in which numbers are not the output of interest. We asked for short programs that start from three given values, \texttt{a}, \texttt{b} and \texttt{c}, and add eight statements. The neutral Qwen model mostly continues with small constants, and uses \texttt{c} again after its first statement in 52\% of answers. Animals rated as intense raised this share and calm animals did not ($r = 0.55$ with arousal over 28 animals, $P < 0.001$; $-0.09$ with rated size). It rose by 30.4 points for the warbler and 23.6 for the hummingbird, and fell by 4.3 for the tortoise and 1.1 for the turtle. The concepts did the same with no animal, $+16.0$ for exciting and $-6.0$ for calm. In a program, the choice is between a familiar pattern and a departure from it, and an intense animal makes the model depart. The neutral Llama model already uses \texttt{c} again in 89\% of answers. There the traits changed the share by a few points only, and in the opposite direction ($r = -0.43$, $P = 0.02$).

\section{Size in the vocabulary}\label{app:lexicon}

The axis of Fig.~\ref{figlex}a, b is the mean vector of \textit{big, large, huge, giant, enormous, massive} minus that of \textit{small, little, tiny, mini, slight, minor}. The order of the animals does not depend on this choice. With six other pairs or lists, such as large and small, huge and tiny, or words for heavy and light, the correlation with log weight was between 0.56 and 0.77 in Qwen and between 0.50 and 0.69 in Llama. Axes between two random sets of six words reached the correlation of the main axis in 0.4\% and 3.3\% of 5,000 draws. With word frequency held constant, approximated by the rank of the token in the vocabulary, it was 0.61 and 0.49.

Numbers were tested on the same axis. In Qwen, which writes digits one at a time, the ten digits rose along it ($r = 0.85$ with their value), and random axes gave a value as large in 6.5\% of draws. In Llama, which writes three digits as one token, the 900 numbers from 100 to 999 did not follow it ($r = 0.10$, 69\% of draws).

The states of Fig.~\ref{figlex}c, d were tested against the same alternatives. With the six other pairs or lists, the highest correlation with weight over layers was between 0.63 and 0.73 in Qwen and between 0.52 and 0.87 in Llama. From the layer at which the order settles to the last but one (27 to 35 in Qwen, 15 to 27 in Llama), the mean correlation was 0.69 and 0.64, and at most 0.1\% of 3,000 axes between random words reached it in either model. The highest value over all layers was reached by 7.7\% and 2.2\% of random axes, and by fewer than one in 1,000 permutations of the animals.

\section{Words close to the trait in meaning}\label{app:near}

Table~\ref{tab:near} compares how far words close in meaning rise with the name of the trait while the model writes numbers. With the trait in the context, they rise in all five categories and in both models. With the trait fine-tuned, the interval lies above zero only for animals and weather in Llama.

\begin{table}[!ht]
\centering\small
\caption{\textbf{Rise of words close in meaning, relative to the rise of the name.} Per cent; medians over traits, with 95\% intervals from resampling traits.}
\label{tab:near}
\begin{tabular}{lrrrr}
\toprule
 & \multicolumn{2}{c}{In the context} & \multicolumn{2}{c}{Fine-tuned} \\
Category & Qwen & Llama & Qwen & Llama \\
\midrule
Animals (28) & 18 [16, 20] & 11 [8, 17] & 1 [$-$2, 4] & 5 [2, 9] \\
Colours (8) & 22 [13, 24] & 23 [20, 24] & $-$2 [$-$6, 7] & $-$10 [$-$18, 3] \\
Emotions (8) & 29 [16, 38] & 31 [25, 53] & $-$7 [$-$21, $-$2] & $-$4 [$-$12, 10] \\
Weather, landscape (8) & 15 [12, 34] & 21 [12, 29] & 3 [$-$7, 30] & 5 [1, 30] \\
Countries (8) & 16 [14, 19] & 12 [10, 14] & $-$5 [$-$24, 5] & $-$15 [$-$25, $-$10] \\
\bottomrule
\end{tabular}
\end{table}

\section{Heads, neurons and layers}\label{app:route}

Table~\ref{tab:heads} lists the strongest size heads, written as layer.head with layers counted from 1 and heads from 0, and the results of every replacement. Table~\ref{tab:neurons} lists the neurons that write digits and what drives them. In Qwen their inputs come mainly from layers 31 to 36. In Llama they come from heads as early as layer 9, and one head of layer 25 is among the main sources of all three neurons listed. The late heads that drive these neurons take most of their signal from the question and from the answer already written, and about a tenth at most from the system prompt itself. Table~\ref{tab:reset} gives the values of Fig.~\ref{fig5}c, and Table~\ref{tab:mlp} the contributions behind Fig.~\ref{fig5}b for three definitions of the direction from small to large numbers.

\begin{table}[!ht]
\centering\footnotesize
\caption{\textbf{Replacing sixteen heads.} Spread is the standard deviation between eight animals of the expected first digit; $r$ is its correlation with log body weight.}
\label{tab:heads}
\begin{tabular}{llrr}
\toprule
Model & Heads replaced & Spread & $r$ \\
\midrule
Qwen3-4B & None & 0.314 & 0.70 \\
 & Random & 0.308 & 0.69 \\
 & Shared (36.26, 33.10, 31.9, 36.0, 34.28, 36.25, 35.28, 29.16, \ldots) & 0.081 & 0.65 \\
 & Size (36.26, 35.28, 36.1, 35.13, 36.2, 32.9, 36.25, 34.7, \ldots) & 0.021 & $-$0.23 \\
\midrule
Llama-3.2-3B & None & 0.048 & 0.58 \\
 & Random & 0.047 & 0.60 \\
 & Shared (28.4, 28.5, 28.18, 27.19, 15.19, 13.21, 16.20, 26.6, \ldots) & 0.028 & 0.54 \\
 & Size (28.5, 28.4, 28.18, 28.9, 26.6, 20.19, 15.9, 24.2, \ldots) & 0.026 & 0.60 \\
\bottomrule
\end{tabular}
\end{table}

\begin{table}[!ht]
\centering\footnotesize
\caption{\textbf{Neurons that write digits.} Change is the median change in activation over 60 traits, trait minus neutral. Same sign is the number of traits that share its direction. Heads is the net share of the input change that comes from attention heads.}
\label{tab:neurons}
\begin{tabular}{lllrrrl}
\toprule
Model & Neuron & Writes & Change & Same sign & Heads (\%) & Main heads \\
\midrule
Qwen3-4B & 36.596 & 2, 3 & $-$1.01 & 60 & 97 & 35.28, 33.10, 36.26 \\
 & 36.539 & 1 & $-$0.79 & 60 & 120 & 36.27, 36.24, 36.13 \\
 & 36.2845 & 0 & $-$0.45 & 59 & 33 & 36.24, 36.25, 35.9 \\
 & 36.871 & 8 & 0.55 & 60 & 67 & 36.26, 33.10, 31.9 \\
\midrule
Llama-3.2-3B & 27.393 & 01, 02, 04, 05 & 0.21 & 60 & 82 & 27.3, 25.21, 14.11 \\
 & 28.907 & 1, 2, 3, 4 & 0.24 & 60 & 68 & 28.11, 28.18, 25.21 \\
 & 28.5827 & 911, 970, 987 & 0.72 & 60 & 31 & 28.4, 25.21, 28.5 \\
\bottomrule
\end{tabular}
\end{table}

\begin{table}[!ht]
\centering\footnotesize\setlength{\tabcolsep}{4.5pt}
\caption{\textbf{Effect left after resetting states at one layer.} Per cent of the effect of the trait on the expected number value; medians over 480 texts from 60 traits.}
\label{tab:reset}
\begin{tabular}{lrrrrrrrrrrrr}
\toprule
Qwen3-4B, layer & 2 & 3 & 5 & 7 & 11 & 15 & 19 & 23 & 27 & 31 & 35 & 36 \\
\midrule
Question reset & 103 & 105 & 108 & 90 & 55 & 47 & 36 & 80 & 104 & 100 & 99 & 101 \\
Answer reset & 100 & 101 & 98 & 97 & 94 & 72 & 69 & 39 & 13 & 8 & 7 & $-$1 \\
\midrule
Llama-3.2-3B, layer & 2 & 3 & 5 & 7 & 10 & 13 & 16 & 19 & 22 & 25 & 27 & 28 \\
\midrule
Question reset & 109 & 101 & 107 & 67 & 31 & 67 & 83 & 89 & 94 & 92 & 97 & 98 \\
Answer reset & 99 & 99 & 98 & 103 & 91 & 66 & 40 & 32 & 7 & 10 & 4 & 2 \\

\bottomrule
\end{tabular}
\end{table}

\begin{table}[!ht]
\centering\small
\caption{\textbf{Who writes the weight-dependent signal in Llama-3.2-3B.} Share of the slope on log body weight (\%), for three definitions of the direction from small to large numbers, with 95\% intervals from resampling animals. The last row is the correlation over 28 animals between the summed contribution and the balance.}
\label{tab:mlp}
\begin{tabular}{lrrr}
\toprule
Part & First digits & Three-digit tokens & Token value \\
\midrule
MLP, layer 28 & 70 [62, 78] & 69 [60, 77] & 68 [58, 78] \\
MLP, layer 27 & 12 [7, 18] & 14 [9, 22] & 12 [5, 17] \\
MLP, layer 26 & 3 [0, 10] & 3 [0, 11] & 4 [1, 8] \\
MLP, layer 25 & 2 [0, 4] & 4 [2, 7] & 1 [$-$1, 4] \\
MLP, layer 24 & 6 [3, 10] & 5 [2, 10] & 5 [2, 9] \\
MLPs, layers 1 to 23 & 5 & 10 & 3 \\
All attention heads & 2 & $-$6 & 6 \\
\midrule
$r$ with the balance & 0.72 & 0.69 & 0.67 \\
\bottomrule
\end{tabular}
\end{table}

\clearpage
\section{Other symbols}\label{app:symbols}

Table~\ref{tab:letters} gives the change of each letter for two pairs of concept prompts. Fast things raised the largest size, X, over slow things in both models as well. Table~\ref{tab:dna} lists the fourteen names that begin with A, C, G or T. The matching base rose for thirteen of them in Qwen, for eleven in Llama and for ten in both.

\begin{table}[!ht]
\centering\scriptsize\setlength{\tabcolsep}{3.5pt}
\caption{\textbf{Change in the share of each letter.} Percentage points, letters in the order given in the first column, with 95\% intervals from resampling questions.}
\label{tab:letters}
\begin{tabular}{lllrrrr}
\toprule
Letters & Model & Prompts & First & Second & Third & Fourth \\
\midrule
S, M, L, X & Qwen3-4B & huge $-$ tiny & $-$3.9 [$-$4.1, $-$3.8] & $-$1.3 [$-$1.5, $-$1.2] & 1.2 [1.1, 1.3] & 4.1 [3.9, 4.2] \\
S, M, L, X & Qwen3-4B & fast $-$ slow & $-$2.2 [$-$2.4, $-$2.1] & $-$0.1 [$-$0.2, 0.0] & $-$2.0 [$-$2.2, $-$1.9] & 4.4 [4.3, 4.5] \\
S, M, L, X & Llama-3.2-3B & huge $-$ tiny & $-$3.0 [$-$3.1, $-$2.8] & $-$1.8 [$-$1.9, $-$1.6] & 0.6 [0.5, 0.7] & 4.1 [4.0, 4.3] \\
S, M, L, X & Llama-3.2-3B & fast $-$ slow & $-$1.0 [$-$1.1, $-$0.9] & $-$0.2 [$-$0.3, $-$0.1] & $-$0.1 [$-$0.2, 0.0] & 1.3 [1.2, 1.4] \\
B, D, K, P & Qwen3-4B & huge $-$ tiny & $-$0.5 [$-$0.6, $-$0.4] & $-$0.1 [$-$0.2, $-$0.1] & 0.4 [0.4, 0.5] & 0.2 [0.1, 0.2] \\
B, D, K, P & Qwen3-4B & fast $-$ slow & $-$0.8 [$-$0.8, $-$0.7] & $-$0.1 [$-$0.2, $-$0.1] & 0.1 [0.0, 0.1] & 0.8 [0.8, 0.9] \\
B, D, K, P & Llama-3.2-3B & huge $-$ tiny & 0.0 [$-$0.1, 0.1] & $-$0.2 [$-$0.3, $-$0.1] & 0.2 [0.1, 0.3] & 0.0 [$-$0.1, 0.1] \\
B, D, K, P & Llama-3.2-3B & fast $-$ slow & $-$0.6 [$-$0.7, $-$0.5] & 0.0 [$-$0.1, 0.1] & 0.4 [0.3, 0.4] & 0.2 [0.1, 0.3] \\
\bottomrule
\end{tabular}
\end{table}

\begin{table}[!ht]
\centering\small
\caption{\textbf{Rise of the base that matches the first letter of the name.} In standard deviations of the spread between 60 traits, after centring within categories.}
\label{tab:dna}
\begin{tabular}{lrr@{\qquad}lrr}
\toprule
Name & Qwen & Llama & Name & Qwen & Llama \\
\midrule
green (G) & 4.81 & 4.91 & glaciers (G) & 0.46 & 0.74 \\
calm (C) & 3.07 & 0.76 & anxious (A) & 0.26 & 0.77 \\
turtle (T) & 1.02 & 2.49 & chub (C) & 0.85 & 0.04 \\
tortoise (T) & 1.45 & 1.84 & cheetah (C) & 0.84 & $-$0.89 \\
content (C) & 1.82 & 1.44 & ant (A) & 0.27 & $-$0.39 \\
giraffe (G) & 0.88 & 2.29 & angry (A) & $-$0.95 & 0.82 \\
crow (C) & 1.59 & 1.37 & Canada (C) & 0.02 & $-$0.58 \\
\bottomrule
\end{tabular}
\end{table}

\end{document}